\documentclass[conference]{IEEEtran}

\usepackage{cite}
\usepackage{amsmath,amssymb,amsfonts}
\usepackage{algorithmic}
\usepackage{graphicx}
\usepackage{textcomp}
\usepackage{xcolor}
\usepackage{booktabs}
\usepackage{tabularx}
\usepackage{multirow}
\usepackage{array}
\usepackage{threeparttable}
\usepackage{dblfloatfix}

\def\BibTeX{{\rm B\kern-.05em{\sc i\kern-.025em b}\kern-.08em
    T\kern-.1667em\lower.7ex\hbox{E}\kern-.125emX}}

\begin{document}

\title{Beyond Physiological Feedback: A Closed-Loop 
Heart-Rate-Adaptive Humanoid Robot Pacer for Exercise Regulation}

\author{
    \IEEEauthorblockN{Jinghao Huang}
    \IEEEauthorblockA{
        \textit{The Hong Kong University of}\\
        \textit{Science and Technology (Guangzhou)}\\
        Guangzhou, China\\
        jhuang401@connect.hkust-gz.edu.cn}
    \and
    \IEEEauthorblockN{Haozhe Li}
    \IEEEauthorblockA{
        \textit{University of Toronto}\\
        Toronto, Canada\\
        haozhehz.li@mail.utoronto.ca}
    \and
    \IEEEauthorblockN{Mary Lin}
    \IEEEauthorblockA{
        \textit{The Hong Kong University of}\\
        \textit{Science and Technology (Guangzhou)}\\
        Guangzhou, China\\
        mlin967@connect.hkust-gz.edu.cn}
    \and[\hfill\mbox{}\par\vspace{1ex}\mbox{}\hfill]
    \IEEEauthorblockN{Jiyao Wang}
    \IEEEauthorblockA{
        \textit{McGill University}\\
        Montreal, Canada\\
        jiyao.wang@mcgill.ca}
    \and
    \IEEEauthorblockN{Dengbo He\textsuperscript{*}}
    \IEEEauthorblockA{
        \textit{The Hong Kong University of}\\
        \textit{Science and Technology (Guangzhou)}\\
        Guangzhou, China\\
        dengbohe@hkust-gz.edu.cn\\
        \textsuperscript{*}Corresponding author}
}

\maketitle

\begin{abstract}
Heart-rate (HR) feedback is widely used to regulate running intensity, yet runners may still exceed prescribed intensity during low-intensity training. Conventional wearables present physiological and pacing information but leave runners to interpret it and execute pace changes, creating an experience-dependent feedback-to-action gap. We present a closed-loop, HR-adaptive humanoid pacing system that converts physiological feedback into a physical pace reference that runners can directly follow. The system measures ECG, estimates HR relative to an individualized target zone, and uses a model-informed PI controller to adjust the speed of a Unitree G1. By following the robot, the runner closes a physiological loop in which HR drives robot pacing and the resulting response is fed back to the controller. We evaluated the system in a within-subject field study with 16 participants. Both conditions provided the same visual HR feedback and auditory pacing cues; robot-mediated regulation (R-HR) additionally provided a moving physical pace reference, compared with smartphone-based self-regulation (self-HR). Outcomes included target-zone tracking, cognitive load, immersion, and system acceptance. Compared with self-HR, R-HR increased time in the target HR zone by 23.1 percentage and reduced target-zone RMSE by 4.89~bpm. R-HR reached the target zone more slowly but reduced HR overshoot and improved post-entry tracking. It also reduced cognitive load by 1.69 points on a seven-point scale, while immersion and system acceptance did not differ significantly. These findings suggest that adding a physical robotic pace reference to digital guidance can improve target-HR regulation and reduce the effort required to translate feedback into running actions.
\end{abstract}


\section{Introduction}
\label{sec:introduction}

Exercise intensity is central to running training programs, which can commonly be categorized into different intensity zones based on heart rate(HR)~\cite{cite1}. Low-intensity aerobic exercise is an important component of endurance training~\cite{cite1,cite37} and can also support cardiovascular health~\cite{cite36}. Helping runners maintain their prescribed intensity is therefore an essential task for pacing assistance systems. HR provides a non-invasive and continuous indicator of physiological load during exercise. Runners therefore commonly use smartwatches, smartphones, and fitness applications to access real-time HR and pace information~\cite{cite2,cite3}.

However, access to real-time feedback does not necessarily enable runners to accurately perform target-HR training. Previous work has documented discrepancies between prescribed and perceived training loads~\cite{cite12} and highlighted the role of training-intensity distribution in endurance exercise~\cite{cite13}, underscoring the difficulty of translating training targets into actual pacing behavior. Even when digital systems provide HR feedback and pacing guidance, runners must translate that guidance into actual changes in running speed~\cite{cite4}. Knowing that a pace adjustment is needed does not ensure accurate execution: runners still rely on bodily sensations and prior experience to judge how to change their pace and whether the adjustment is sufficient~\cite{cite5}.

\begin{figure*}[t]
    \centering
    \includegraphics[width=\textwidth]{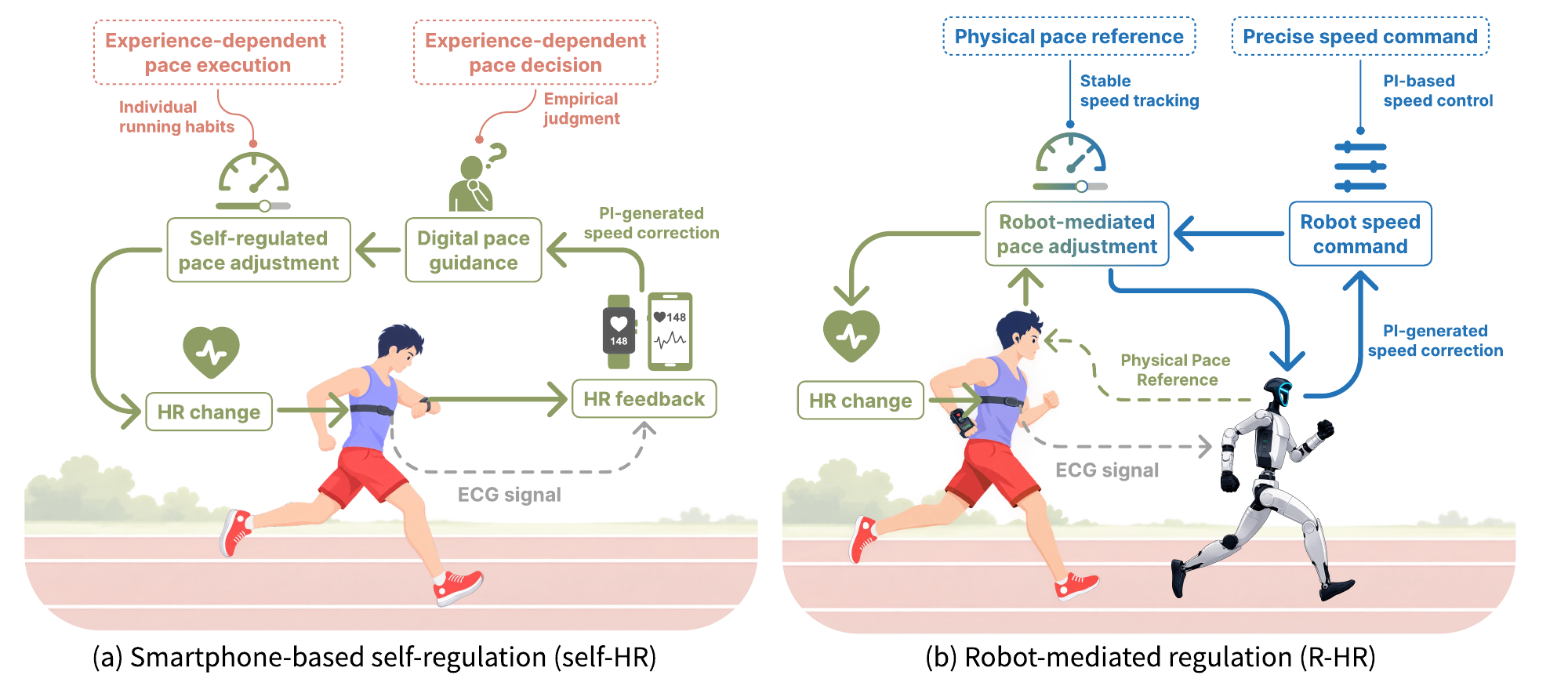}
    \caption{Two implementations of the same HR-driven PI control: digitally guided self-execution (self-HR) and robot-enacted physical pacing (R-HR).}
    \label{fig:feedback_to_embodied_regulation}
\end{figure*}

An embodied robotic pacer can make pacing guidance directly followable. As illustrated in Fig.~\ref{fig:feedback_to_embodied_regulation}, both conditions in this study used the same HR-driven PI control law and provided visual HR feedback and auditory pacing cues. Under self-HR, runners translated these cues into pace adjustments themselves. Under R-HR, the controller additionally adjusted the robot's speed, providing a physical reference that runners could follow. This reference may reduce the effort required to estimate and execute bodily speed changes, thereby improving HR regulation and reducing cognitive load. Following a moving robot may also affect immersion and system acceptance.

Nevertheless, it remains unclear whether robot-mediated HR regulation can improve exercise-intensity control and how it affects runners' subjective experience. To investigate these questions, we developed a closed-loop humanoid pacing system driven by real-time HR and evaluated it in a within-subject field study with 16 participants. We compared smartphone-based self-regulation (self-HR) with robot-mediated regulation (R-HR). Under self-HR, runners viewed their HR and pace on a smartphone and adjusted their pace themselves. Under R-HR, the robot automatically adapted its forward speed according to the runner's real-time HR, while the runner regulated their exercise intensity primarily by following the robot.

Based on this comparison, we address the following research questions:

\begin{itemize}
    \item \textbf{RQ1:} Compared with smartphone-based self-regulation, how does robot-mediated HR regulation affect target-HR regulation performance?
    
    \item \textbf{RQ2:} Compared with smartphone-based self-regulation, how does robot-mediated HR regulation affect runners' subjective regulation experience?
\end{itemize}

Our results show that R-HR increased time within the individualized target HR zone by 23.1 percentage and reduced Zone-RMSE by 4.89~bpm compared with self-HR. Although R-HR required more time to reach the target zone, it substantially reduced HR overshoot and improved post-entry stability. Questionnaire results further show that R-HR significantly reduced runners' cognitive load, whereas no significant differences were detected in immersion or system acceptance. These findings suggest that robot-mediated regulation can improve target-HR maintenance and reduce the burden of translating physiological feedback into pacing actions, although these benefits do not necessarily translate into greater immersion or system acceptance.

The main contributions of this work are as follows:

\begin{itemize}
    \item We design and implement a closed-loop, HR-adaptive humanoid pacing system that converts real-time physiological feedback into a physical pace reference that runners can directly follow.
    
    \item Through a within-subject field study, we demonstrate that robot-mediated regulation increases target-zone occupancy and reduces HR overshoot, while revealing a temporal trade-off between slower target acquisition and more stable zone maintenance.
    
    \item We characterize the subjective effects of robot-mediated regulation, showing that it significantly reduces cognitive load without significantly altering immersion or system acceptance.
\end{itemize}

\section{Related Work}

\subsection{Wearable Feedback and Closed-Loop Heart-Rate Regulation}

Wearable devices provide runners with real-time information about HR, pace, and exercise state, and support training through visual, auditory, or haptic feedback~\cite{cite16}. However, these systems primarily present information, leaving runners to interpret the feedback, determine the required pace adjustment, and translate it into bodily action.

Previous studies have developed various HR--exercise-workload models and corresponding closed-loop HR controllers~\cite{cite18,cite22,cite11}. Wang and Hunt further developed a self-paced treadmill system in which the target speed was presented visually and actively followed by the runner, while the treadmill adjusted its belt speed according to the runner's position~\cite{cite28}. Despite their different execution mechanisms, these systems rely on a stationary treadmill platform and therefore cannot be directly applied to outdoor free running.

To extend closed-loop HR regulation to outdoor running, Hunt and Hunt developed a smartphone-based implementation that calculated and displayed the target and measured running speeds, leaving the runner to adjust their pace accordingly~\cite{cite4}. This implementation brought HR-driven speed decisions outdoors but provided no system-controlled physical agent capable of enacting the target speed. Consequently, the translation from a digital speed command into bodily action remained the responsibility of the runner.

\subsection{Robotic Exercise Coaching and Embodied Pacing}

Robots have been used in exercise settings for movement demonstration, training guidance, and behavioral motivation. Fasola and Matari\'c developed a socially assistive robotic exercise coach for older adults~\cite{cite23}, while Winkle et al.\ presented a Couch-to-5K robot coach that provided walk--run instructions and social support~\cite{cite24}. Joggobot and IRuCoR further explored robotic running companionship, track navigation, and running-form feedback~\cite{cite25,cite26}. These studies demonstrate the potential of robots in exercise training, but primarily focus on social support, movement guidance, or navigation rather than adapting physical pacing based on real-time physiological feedback.

The closest system to ours is Snoopie, a quadrupedal robotic pacer that determines challenge and recovery speeds from the runner's performance during a calibration phase and executes these speeds over predefined time intervals. Snoopie improved the accuracy and consistency with which runners followed the target pace~\cite{cite27}. However, its training protocol followed a predetermined speed sequence and did not update the robot's pace based on the runner's continuous physiological responses during exercise.

Overall, these two lines of research present complementary limitations. Closed-loop HR control can compute a target speed from physiological feedback, but its execution during free running still largely depends on the runner. Embodied robotic pacers can provide a directly followable physical pace reference, but typically determine their speed from predefined protocols or pre-exercise calibration. Our work combines these capabilities by continuously adapting the robot's pace to the runner's real-time HR and closing the control loop through the physiological response produced as the runner follows a humanoid robot, which can allow a human-like running posture and can better mimic a human pacer than dogs, drone or vehicle used in previous studies (e.g., ~\cite{cite25,cit26,cite27}).

\section{Running System Design}
\label{sec:system_design}

\begin{figure}[t]
    \centering
    \includegraphics[width=\linewidth]{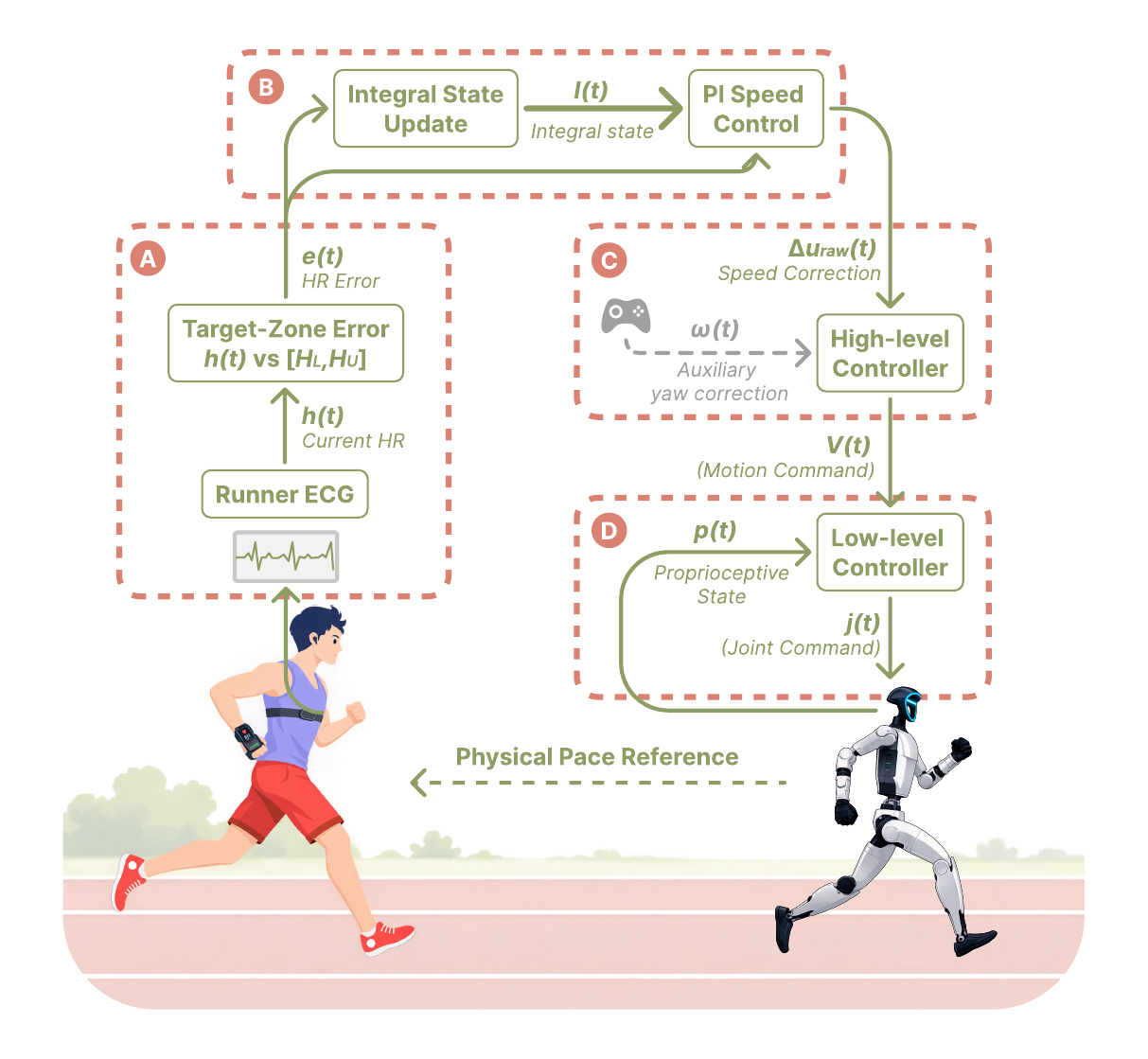}
    \caption{Closed-loop architecture of the HR-adaptive humanoid pacing system. }
    \label{fig:system_overview}
\end{figure}

We developed a closed-loop, HR-adaptive humanoid pacing system that converts a runner's real-time physiological feedback into a directly followable physical pace reference. As shown in Fig.~\ref{fig:system_overview}, the system continuously acquires the runner's Electrocardiography (ECG) and adjusts the forward speed of a Unitree G1 according to the deviation of the estimated HR from an individualized target zone. By following the robot, the runner changes their pace, and the resulting HR response is fed back to the controller, forming a closed physiological interaction loop.

The system consists of ECG sensing and target-zone calculation, HR-driven PI speed control, high-level motion-command generation, and low-level robot motion control. The HR controller determines the robot's target forward speed, while the low-level policy converts the resulting motion command into joint-level actions that produce a physical pace reference for the runner.

\subsection{ECG Sensing and Individualized Target Heart Rate}
\label{sec:hr_sensing}

Before each experiment, an individualized target HR zone was determined from the runner's age and daily resting HR \(H_{\mathrm{rest}}\). Maximum HR was estimated as \(H_{\max}=208-0.7\times\mathrm{Age}\) using the Tanaka formula~\cite{cite9}, and heart-rate reserve was calculated as \(\mathrm{HRR}=H_{\max}-H_{\mathrm{rest}}\)~\cite{cite10}. The target zone was set to 60--70\% HRR, with lower and upper bounds \(H_L=H_{\mathrm{rest}}+0.60\,\mathrm{HRR}\) and \(H_U=H_{\mathrm{rest}}+0.70\,\mathrm{HRR}\), respectively.

ECG signals were acquired from a chest-worn sensor at 500~Hz. The raw ECG was converted into beat-to-beat HR \(h^{\mathrm{beat}}(t)\)  using a Pan--Tompkins-based QRS detection and RR-interval analysis pipeline~\cite{cite15}. Abnormal RR intervals were rejected, and missed R peaks were compensated for during HR estimation; during communication interruptions, the last valid HR estimate was retained while the system continuously attempted to reconnect. Short-term fluctuations were subsequently suppressed using an exponentially weighted moving average (EWMA)~\cite{cite14}: \(h(t)=0.12h^{\mathrm{beat}}(t)+0.88h(t^-)\), where \(h(t^-)\) denotes the HR estimate before the current update.

The controller used a deadband error \(e(t)\), defined as zero when \(h(t)\in[H_L,H_U]\), \(H_L-h(t)\) when \(h(t)<H_L\), and \(H_U-h(t)\) when \(h(t)>H_U\). Thus, the error was positive below the target zone and negative above it, driving the robot to increase or decrease its forward speed, respectively.

\subsection{Heart-Rate-Driven Speed Control}
\label{sec:hr_speed_control}

Because HR responds to changes in running speed with a physiological delay, the system uses a PI controller to combine the current HR error with its accumulated history. Controller design was informed by the population-average heart-rate--speed model identified by Wang and Hunt~\cite{cite11}:

\begin{equation}
P(s)
=
\frac{\Delta H(s)}{\Delta U(s)}
=
\frac{24.70}
{(18.60s+1)(37.95s+1)},
\label{eq:hr_speed_model}
\end{equation}

where \(P(s)\) represents the nominal speed-to-HR dynamics, with \(\Delta U(s)\) and \(\Delta H(s)\) denoting speed and HR variations, respectively. This model was used as a nominal basis for controller design rather than as an individually identified physiological model.

The integral state was initialized as \(I(0)=0\) and updated every \(T_s=5\)~s. At each update, the candidate integral state was set to zero when \(e(t)=0\). If the error changed sign, the previous accumulation was discarded, and the integral was reinitialized as \(e(t)T_s\); otherwise, it was updated as \(I(t-T_s)+e(t)T_s\). The resulting state \(I(t)\) was limited to \(\pm I_{\max}\), where \(I_{\max}=450~\mathrm{bpm\cdot s}\). This reset and limiting strategy reduces integral windup and the delay in reversing the direction of speed regulation.

We used a proportional gain of \(K_P=0.0207~\mathrm{(m/s)/bpm}\) and an integral gain of \(K_I=0.000544~\mathrm{(m/s)/(bpm\cdot s)}\), which weights the current HR error and accumulated error, respectively. At each speed-execution time, the controller calculated the raw speed correction as \(\Delta u^{\mathrm{raw}}(t)=K_Pe(t)+K_I\,I(t)\). The selection of \(K_P\), \(K_I\), and \(I_{\max}\) is detailed in Appendix~\ref{app:pi_gains}.

\subsection{High-Level Motion Command Generation}
\label{sec:high_level_command}

\subsubsection{Longitudinal Pace Execution}

Let \(k\) index the 5-s PI updates and \(n\) index the 30-s speed executions, with \(T_s=5~\mathrm{s}\) and \(T_a=30~\mathrm{s}\). According to the nominal model in Eq.~\eqref{eq:hr_speed_model}, a speed step reaches approximately \(30.2\%\) of its steady-state HR response after 30~s. This execution interval allowed an early physiological response to be observed while retaining multiple speed adjustments within the 400-m task.

At each execution time, the PI-generated speed increment was clipped to \(\pm0.5~\mathrm{m/s}\), rounded to the nearest multiple of \(0.1~\mathrm{m/s}\), and added to the previous forward-speed command. The resulting command was constrained to \(1.0\)--\(2.5~\mathrm{m/s}\). The initial commanded speed was \(2.2~\mathrm{m/s}\), and the command remained constant between execution times.

\subsubsection{Experimental Yaw Correction}

The closed-loop control investigated in this study was limited to HR-driven longitudinal pacing. Autonomous steering was outside the scope of the current prototype; therefore, an experimenter supplied the yaw-rate command \(\omega_z(t)\) through an independent teleoperation channel to correct the robot's direction on the track. This auxiliary steering channel was used only to keep the robot aligned with the track and was not part of the HR-regulation loop. It did not override the HR-controlled forward speed. The resulting high-level motion command was represented as \(\mathbf v(t)=[u(t),\,\omega_z(t)]^\top\).

\subsection{Low-Level Motion Control}
\label{sec:low_level_control}

The low-level controller converted the high-level motion command into executable joint-level commands for the Unitree G1. Given the desired motion command \(\mathbf v(t)\) and the robot's current body state \(\mathbf p(t)\), the joint-level command was generated as \(\mathbf j(t)=\pi_{\ell}\!\left(\mathbf v(t),\mathbf p(t)\right)\).

We implemented the low-level controller \(\pi_{\ell}\) using the SONIC whole-body control framework~\cite{cite8}. Its simulation-trained reinforcement-learning policy tracks motion references generated from the commanded forward speed and yaw rate, producing joint-position targets for stable locomotion.

\section{User Study}
\label{sec:user_study}

\subsection{Participants and Study Design}

To evaluate the proposed HR-adaptive robotic pacer, we conducted a two-condition within-subject study comparing smartphone-based self-regulation (self-HR) with robot-mediated HR regulation (R-HR) in terms of HR-regulation performance and running experience. Sixteen participants were recruited (\(M_{\mathrm{age}}=24.9\) years, \(SD=3.9\), range: 18--34 years; eight men and eight women). All participants were able to complete a continuous 400-m run. All participants provided written informed consent. Each participant completed both conditions, with condition order counterbalanced across participants.

\subsection{Experimental Conditions}

Both conditions used the same ECG-processing pipeline, individualized target HR zone, PI control law, controller parameters, and update schedule. Participants were informed of their target HR range before each trial. During running, the smartphone displayed numerical HR with a blue, green, or red background indicating HR below, within, or above the target zone, respectively. Corresponding audio cues instructed participants to ``speed up,'' ``maintain the current speed,'' or ``slow down.''

\begin{figure}[t]
    \centering
    \includegraphics[width=\linewidth]{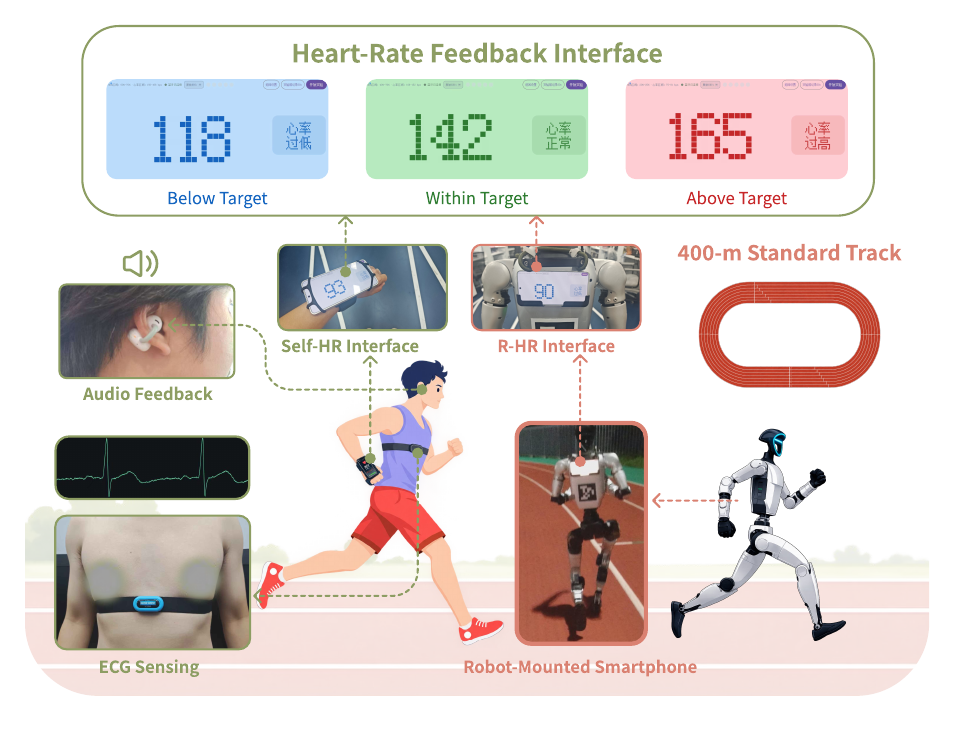}
    \caption{Experimental setup and feedback configurations for the self-HR and R-HR conditions. }
    \label{fig:user_study_setup}
\end{figure}

Under self-HR, the smartphone was secured to the participant's arm, and the runner used these cues to adjust their pace. Under R-HR, the smartphone interface was mounted on the robot's back, and the same visual and auditory feedback remained available. The PI controller additionally updated the robot's forward speed, allowing the runner to implement pace adjustments by following its motion. Self-HR runners started at a self-selected pace, whereas the robot's initial commanded speed was \(2.2~\mathrm{m/s}\). Figure~\ref{fig:user_study_setup} summarizes the experimental setup and feedback configurations.

\subsection{Apparatus and Procedure}

The study was conducted on a 400-m standard track. Participants wore a WISEWOW chest-worn ECG sensor for continuous ECG recording. In the R-HR condition, the robot's forward speed was regulated by the HR-control system described in Section~\ref{sec:system_design}.

Before the experiment, each participant's age and resting HR, obtained from smartwatch monitoring over at least 24~h, were used to determine the individualized target HR zone. In this study, we targeted the Zone~2 training, given that it is commonly recommended for fat utilization and mitochondrial efficiency~\cite{cite37}. Before each condition, participants completed the same standardized stretching, walked 100~m, jogged 200~m at their usual warm-up pace, and walked another 100~m before the 400-m experimental run. The two trials were separated by at least 24~h. After each trial, participants completed a subjective questionnaire.

\subsection{Outcome Measures and Statistical Analysis}
\label{sec:outcomes_statistics}

The primary HR outcomes were full-trial time in range (TIR, i.e., Zone~2 training), defined as the percentage of time within the individualized target zone, and Zone-RMSE, defined as the root mean square deviation from the nearest zone boundary, with zero assigned within the zone. Secondary outcomes included time to first stable entry (the first continuous 5-s period within the zone), maximum overshoot, and post-entry TIR and Zone-RMSE. To assess whether unequal trial durations influenced the results, we recalculated TIR and Zone-RMSE using the same initial time window for each participant's trials, ending at the duration of the shorter trial. 

To characterize in-trial pace transmission, the PI-commanded speed, measured robot speed, runner speed, and HR were synchronized on a common trial timeline. The realized speeds of the robot and runner were estimated by fusing GPS measurements with IMU signals recorded from the robot and the runner, respectively. For each R-HR trial, the robot command-execution error was calculated as the measured robot speed minus the PI-commanded speed. We reported its signed mean, MAE, and  RMSE. Relative MAE was calculated by dividing the trial-level MAE by the mean PI-commanded speed. 

Subjective outcomes comprised cognitive load, immersion, and system acceptance, measured using seven-point Likert scales and aggregated as described in Appendix~\ref{app:questionnaire}.

Condition effects were tested using the one-way repeated-measures ANOVA (\(n=16\)), with the experimental condition (R-HR vs. self-HR) as the independent variable. We report paired mean differences (R-HR minus self-HR), and 95\% confidence intervals (95\% CI) for all significant main effects. Holm correction was applied across all outcomes, with significance set at \(p<.05\).

\section{Results}
\label{sec:results}

\subsection{In-Trial Pace-Command Execution and Runner Following}

Figure~\ref{fig:pace_hr_trajectories}a provides a descriptive view of the in-trial pace trajectories. Self-HR runners initially adopted and maintained higher speeds, whereas under R-HR, the measured robot and runner speeds remained close and broadly tracked PI-commanded speed.

Across the 16 R-HR trials, all metrics were first calculated within each participant and are reported as \(M\pm SD\) across participants. Relative to the PI-commanded speed, the robot exhibited a mean signed error of \(-0.062\pm0.107~\mathrm{m/s}\). The command-tracking MAE and RMSE were \(0.182\pm0.043~\mathrm{m/s}\) and \(0.231\pm0.047~\mathrm{m/s}\), respectively. The MAE corresponded to \(9.8\pm3.3\%\) of the mean commanded speed, and the robot remained within \(\pm0.2~\mathrm{m/s}\) of the command for \(63.6\pm16.2\%\) of the trial duration.

Despite this command-tracking error, runners generally maintained a speed close to the robot's realized speed. The runner--robot speed MAE was \(0.103\pm0.055~\mathrm{m/s}\). The synchronized robot and runner speeds showed a mean within-trial correlation of \(r=0.738\pm0.297\). Thus, although the robot did not reproduce the PI-commanded speed exactly, runners generally followed its realized physical pace during the R-HR trials.

\subsection{RQ1: Target-HR-Zone Tracking}

\begin{figure}[!h]
    \centering
    \includegraphics[width=\linewidth]{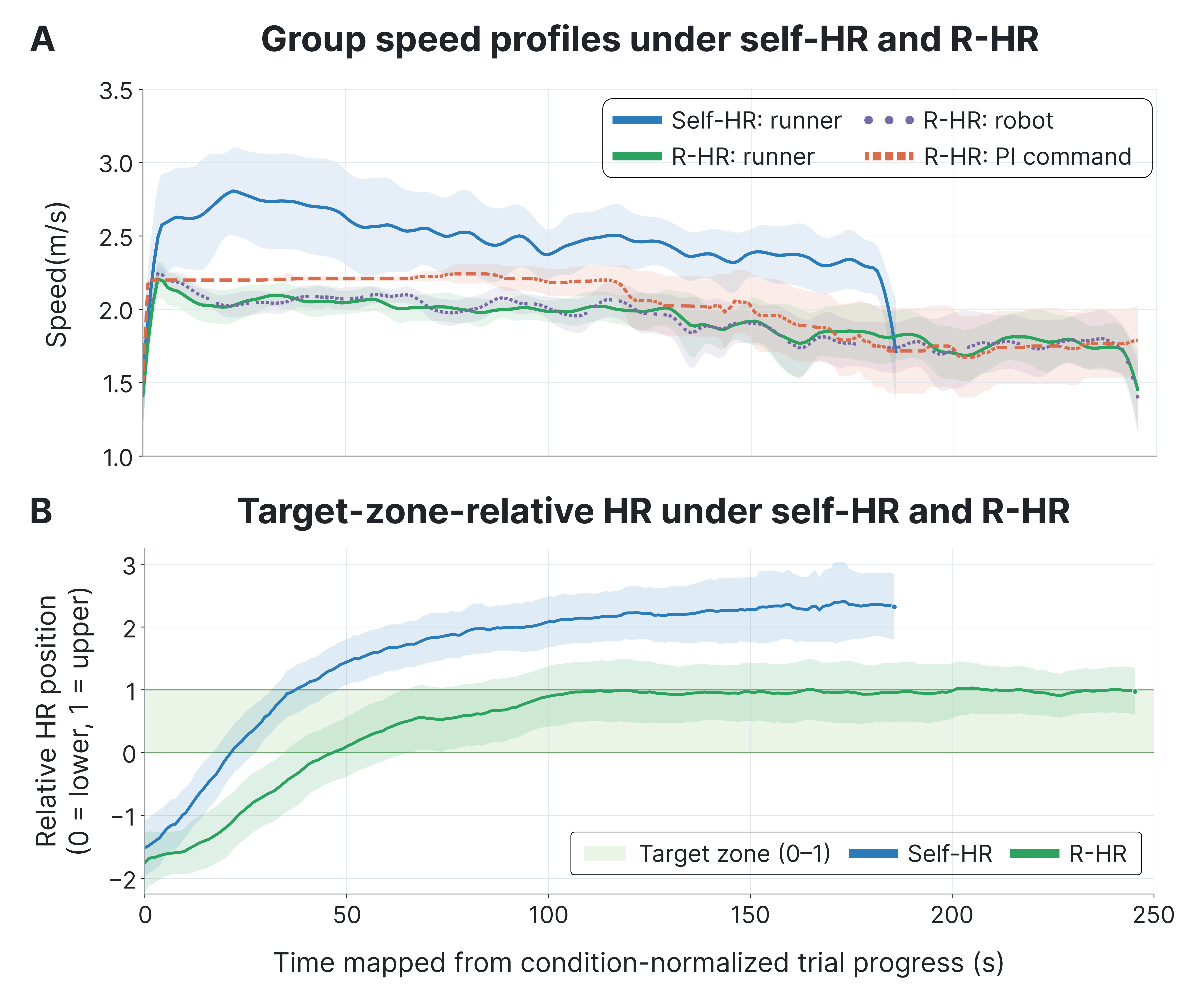}
   \caption{Condition-level pace and target-zone-relative HR trajectories under self-HR and R-HR. (a) Runner speed under both conditions, together with the PI-commanded and measured robot speeds under R-HR. (b) HR expressed relative to the individualized target zone as \((\mathrm{HR}-H_L)/(H_U-H_L)\), such that values from \(0\) to \(1\) denote the target zone. Individual trials were normalized to relative progress and rescaled to the mean duration of each condition (self-HR: \(185.7\)~s; R-HR: \(245.3\)~s). Lines and shaded bands show across-participant means and pointwise 95\% CIs (\(n=16\) per condition). All numerical temporal outcomes were calculated from unscaled data.}
    \label{fig:pace_hr_trajectories}
\end{figure}

Table~\ref{tab:overall_results} summarizes the target-HR-zone tracking results. Compared with self-HR, R-HR increased TIR by \(23.1\) percentage and reduced Zone-RMSE by \(4.89~\mathrm{bpm}\) (both \(p\leq.002\)). The two conditions also exhibited different temporal patterns. R-HR took longer to reach the target zone but substantially reduced maximum HR overshoot and achieved higher TIR and lower Zone-RMSE after target-zone entry
(Table~\ref{tab:overall_results}). The corresponding HR trajectories are shown in Fig.~\ref{fig:pace_hr_trajectories}b. Under self-HR, the higher running speed coincided with HR rising above the target zone, whereas under R-HR, the coordinated reduction in commanded, robot, and runner speeds accompanied HR stabilization near the upper target-zone boundary. An equal-duration sensitivity analysis yielded the same overall pattern, indicating that the improvements under R-HR cannot be explained solely by its longer trial duration.

\begin{table*}[!t]
\caption{Summary of objective HR-regulation performance and subjective running experience under self-HR and R-HR.}
\label{tab:overall_results}
\centering
\footnotesize
\setlength{\tabcolsep}{3.5pt}
\renewcommand{\arraystretch}{1.12}

\begin{threeparttable}
\begin{tabularx}{\textwidth}{
@{}
>{\raggedright\arraybackslash}p{2.05cm}
l
cc
>{\centering\arraybackslash}X
ccc
@{}
}
\toprule
Category &
Outcome &
\shortstack{self-HR\\($M\pm SD$)} &
\shortstack{R-HR\\($M\pm SD$)} &
\shortstack{R-HR $-$ self-HR\\{[95\% CI]}} &
$F(1,15)$ &
$p$ &
$\eta_p^2$ \\
\midrule

\multirow{2}{2.25cm}{Overall HR performance}
& Full-trial TIR (\%)
& $16.4\pm17.5$
& $39.6\pm24.0$
& $+23.1$ pp $[10.6,35.6]$
& 15.50 & .001 & .508 \\

& Full-trial Zone-RMSE (bpm)
& $13.71\pm6.20$
& $8.82\pm3.14$
& $-4.89$ $[-7.70,-2.09]$
& 13.82 & .002 & .480 \\

\cmidrule(lr){1-8}

\multirow{4}{2.25cm}{HR temporal characteristics}
& First stable entry (s)
& $23.1\pm10.9$
& $52.9\pm30.6$
& $+29.8$ $[14.9,44.6]$
& 18.28 & $<.001$ & .549 \\

& Maximum overshoot (bpm)
& $20.81\pm11.22$
& $6.95\pm7.44$
& $-13.86$ $[-17.15,-10.56]$
& 80.28 & $<.001$ & .843 \\

& Post-entry TIR (\%)
& $17.4\pm22.8$
& $54.5\pm35.9$
& $+37.1$ pp $[19.3,55.0]$
& 19.61 & $<.001$ & .567 \\

& Post-entry Zone-RMSE (bpm)
& $13.39\pm7.37$
& $3.77\pm5.00$
& $-9.61$ $[-11.86,-7.37]$
& 83.57 & $<.001$ & .848 \\

\cmidrule(lr){1-8}

\multirow{3}{2.25cm}{HR sensitivity analysis}
& Trial duration (s)
& $185.7\pm23.3$
& $245.3\pm26.6$
& $+59.7$ $[44.9,74.4]$
& 74.49 & $<.001$ & .832 \\

& Equal-duration TIR (\%)
& $16.4\pm17.5$
& $36.1\pm19.8$
& $+19.7$ pp $[8.8,30.6]$
& 14.80 & .002 & .497 \\

& Equal-duration Zone-RMSE (bpm)
& $13.71\pm6.20$
& $9.56\pm2.80$
& $-4.15$ $[-7.07,-1.23]$
& 9.19 & .008 & .380 \\

\cmidrule(lr){1-8}

Cognitive load
& Composite score
& $4.09\pm0.85$
& $2.41\pm0.77$
& $-1.69$ $[-2.24,-1.14]$
& 43.15 & $<.001$ & .742 \\

\cmidrule(lr){1-8}

Immersion
& Composite score
& $4.79\pm1.23$
& $5.22\pm0.73$
& $+0.43$ $[-0.42,1.27]$
& 1.15 & .300 & .071 \\

\cmidrule(lr){1-8}

System acceptance
& Composite score
& $4.75\pm1.51$
& $5.75\pm0.81$
& $+1.00$ $[0.01,1.99]$
& 4.59 & .098 & .234 \\

\bottomrule
\end{tabularx}

\begin{tablenotes}[flushleft]
\footnotesize
\item Values are reported as mean $\pm$ SD. Differences are calculated
as R-HR minus self-HR, with 95\% CIs for paired mean differences.
All reported $p$-values are Holm-adjusted. TIR, time in
range; pp, percentage.
\end{tablenotes}
\end{threeparttable}
\end{table*}

\subsection{RQ2: Subjective Running Experience}

All three questionnaire scales showed good internal consistency. Cronbach's \(\alpha\) values under self-HR and R-HR were .805 and .828 for the 10-item cognitive-load scale, .951 and .829 for the 10-item immersion scale, and .936 and .858 for the four-item system-acceptance scale, respectively.

R-HR significantly reduced cognitive load (Table~\ref{tab:overall_results}). The composite score decreased from \(4.09\pm0.85\) under self-HR to \(2.41\pm0.77\) under R-HR, corresponding to a paired mean difference of \(-1.69\) points (\(p_{\mathrm{Holm}}<.001\)). In contrast, no significant difference was detected in immersion. System acceptance was numerically higher under R-HR, but the difference was not significant after Holm correction (\(p_{\mathrm{Holm}}=.098\)). Thus, R-HR reduced cognitive load but did not significantly alter immersion or system acceptance.

\section{Discussion}
\label{sec:discussion}

Overall, R-HR increased full-trial TIR by 23.1 percentage, reduced Zone-RMSE by \(4.89~\mathrm{bpm}\), suppressed HR overshoot, and improved post-entry regulation, despite slower target-zone acquisition. It also reduced cognitive load from 4.09 to 2.41, whereas immersion and system acceptance did not differ significantly. These findings suggest that robotic pacing primarily benefits runners by converting physiological feedback into a directly followable physical pace reference, thereby improving HR regulation while reducing the burden of translating feedback into bodily action.

\subsection{The Role of the Physical Robotic Pace Reference}
\label{sec:discussion_pacing_role}

The slower target-zone acquisition under R-HR can be partly explained by the different initial pacing patterns. Although both conditions used the same PI control law, self-HR runners began at a self-selected pace, whereas R-HR began from a robot speed of \(2.2~\mathrm{m/s}\). As shown descriptively in Fig.~\ref{fig:pace_hr_trajectories}, runners adopted a substantially higher initial speed under self-HR, resulting in a faster HR increase and earlier target-zone entry. The more conservative initial reference under R-HR slowed the initial HR response. The conservative initialization under R-HR may explain its delayed target-zone entry. A physical pace reference may also help runners maintain intensity targets matched to their readiness, which could be valuable for inactive or less-fit individuals susceptible to cardiovascular events during unaccustomed vigorous exertion~\cite{cite36}, though its longer-term health benefits remain to be evaluated.

The conditions diverged more clearly after this initial phase. Under self-HR, runners maintained a higher pace while HR continued to rise beyond the target-zone upper bound. In contrast, R-HR produced lower maximum overshoot and Zone-RMSE and more stable post-entry regulation. This pattern suggests that, without a continuously followable external pace reference, runners may tend to sustain a higher exercise intensity even when digital feedback indicates that a pace reduction is needed. This interpretation is consistent with previous observations that prescribed low-intensity training may be performed at higher-than-intended intensities~\cite{cite12,cite13}. The value of R-HR, therefore, lies in externalizing that correction as a continuous physical pace reference and reducing reliance on the runner's subjective estimation and execution of the required adjustment.

\subsection{Cognitive Offloading and Experiential Trade-offs}
\label{sec:discussion_experience}

Both conditions provided visual HR feedback and auditory pacing cues generated within the same control framework. Under self-HR, runners still had to translate these cues into bodily speed changes, using their own judgment to estimate and execute the required adjustment. Under R-HR, the robot's motion provided an additional physical reference, allowing runners to adjust their pace primarily by following it. The lower cognitive-load score under R-HR is consistent with reduced effort in implementing pacing guidance, although this mechanism was not directly measured.

However, this cognitive benefit did not translate into significantly greater immersion or system acceptance. One possible explanation is that following a moving humanoid robot introduces spatial and safety-related interaction demands that are absent from smartphone-based regulation. Previous human-robot interaction studies indicate that robot speed and separation can affect human comfort, while more legible and predictable trajectories can improve perceived safety~\cite{cite31,cite32}. Runners may therefore have allocated attention to the robot's steering, speed changes, and relative distance. A second possibility is a mismatch between the conservative R-HR pace and runners' preferred pacing patterns. Free-living runners tend to adopt a characteristic preferred speed~\cite{cite33}, while matched-intensity experiments have found less positive affect and enjoyment when exercise intensity is externally imposed rather than self-selected~\cite{cite34,cite35}. Thus, restricting runners to a pace that differs from their habitual preference may have reduced the appeal of R-HR despite its physiological benefits. These findings suggest that future robotic pacing systems should support both cognitive offloading and experiential adaptability while accommodating individual differences in preferred pace, perceived safety, and desired control.

\section{Limitations and Conclusion}
\label{sec:limitations}

First, this study focused on HR-driven longitudinal pacing, and yaw corrections were supplied by an experimenter through an auxiliary channel that did not alter the PI-generated forward-speed commands. Turning could nevertheless affect the realized forward speed and reduce end-to-end tracking fidelity. The command-tracking MAE was \(0.182~\mathrm{m/s}\), potentially due to forward--yaw coupling, track-surface variations, and GPS--IMU estimation error. However, runners closely matched the robot's realized speed, with an MAE of \(0.103~\mathrm{m/s}\) and a mean within-trial correlation of \(\bar{r}=.738\). The robot, therefore, still provided a followable physical pace reference. Future work should jointly optimize forward-speed and yaw-rate tracking in the low-level reinforcement-learning policy. Structured tracks may use visual line detection and heading control, whereas open environments would further require localization, planning, dynamic obstacle avoidance, human--robot distance monitoring, and fail-safe stopping.

Second, the evaluation was limited to 16 young adults and a single 400-m task. The population-average HR--speed model, fixed PI gains, and common initial speed cannot fully capture individual differences in physiological response and preferred pacing. Such mismatches may have contributed to variation in regulation performance and may also have limited improvements in immersion and system acceptance. Future systems could use warm-up and early-response data to personalize the initial speed, model parameters, and execution interval.

Third, the short task also did not evaluate cardiovascular drift or sustained robot operation~\cite{cite30}. Nevertheless, the observed improvements in target-zone tracking, HR overshoot, and post-entry stability demonstrate the short-term value of converting physiological feedback into a physical pace reference. This mechanism may be particularly useful during longer low-intensity runs, in which pace must be continually adapted to evolving physiological responses. Its long-term value remains to be established through longer and repeated training sessions.

Overall, we presented a closed-loop, HR-adaptive humanoid pacer that converts real-time physiological feedback into a physical pace reference. In this 400-m study, the complete R-HR configuration improved target-zone tracking and reduced self-reported cognitive load relative to digitally guided self-execution. These results provide initial evidence for robot-enacted physiological regulation while motivating matched-control studies, individualized control, autonomous navigation, and longer-duration evaluation.

\begin{center}
    \footnotesize
    This work has been submitted to the IEEE for
    possible publication. Copyright may be transferred
    without notice, after which this version may no
    longer be accessible.
\end{center}

\appendices
\section{Nominal PI Gain and Integral-Limit Selection}
\label{app:pi_gains}

This appendix summarizes the nominal selection of \(K_P\), \(K_I\), and \(I_{\max}\). The implemented multirate incremental control law is described in Sections~\ref{sec:hr_speed_control} and~\ref{sec:high_level_command}.

\subsection{Nominal Gain Selection}

We used the population-average heart-rate--speed model \(P(s)=24.70/[(18.60s+1)(37.95s+1)]\) identified by Wang and Hunt~\cite{cite11}. Its input describes deviations from a reference running speed, whereas the implemented controller generates increments added to the previous speed command. The nominal continuous-time PI controller was represented by the transfer function \(C(s)=K_P+K_I/s=K_P(T_Is+1)/(T_Is)\), where \(T_I=K_P/K_I\) is the integral time constant. We set \(T_I=37.95~\mathrm{s}\) so that the controller zero cancelled the slower model pole. The resulting characteristic equation was \(18.60\times37.95s^2+37.95s+24.70K_P=0\). Applying the critical-damping condition gives \(K_P=37.95/(4\times18.60\times24.70)\approx0.0207~\mathrm{(m/s)/bpm}\) and \(K_I=K_P/T_I\approx0.000544~\mathrm{(m/s)/(bpm\cdot s)}\).

These values provide a model-informed scale for converting HR error into a speed correction. 

\subsection{Integral Limit}

The integral limit was selected from the per-execution speed-increment budget. The maximum increment \(\Delta u_{\max}=0.5~\mathrm{m/s}\) corresponds, under the nominal steady-state gain, to a reference HR error of \(e_d=24.70\times0.5=12.35~\mathrm{bpm}\). Approximately allocating the remaining increment budget to the integral term gives \(I_{\max}\approx(\Delta u_{\max}-K_Pe_d)/K_I\approx449~\mathrm{bpm\cdot s}\). We therefore used the rounded implementation value \(I_{\max}=450~\mathrm{bpm\cdot s}\), corresponding to a maximum integral contribution of approximately \(K_II_{\max}=0.245~\mathrm{m/s}\). The final output saturation strictly limits each speed increment to \(\pm0.5~\mathrm{m/s}\).

\section{Questionnaire Items and Scoring}
\label{app:questionnaire}

We used a study-specific questionnaire comprising 24 items. All items were rated on a seven-point Likert scale (\(1=\) strongly disagree; \(7=\) strongly agree). Negatively worded items marked with \(^{R}\) were reverse-scored as \(8-x\). The cognitive-load score was calculated as the mean of TL1--TL5 and SR1--SR5; the immersion score as the mean of FL1--FL5 and EN1--EN5; and the system-acceptance score as the mean of SA1--SA4. All composite scores ranged from 1 to 7.

\begin{table}[h]
\caption{Questionnaire items used in the user study.}
\label{tab:questionnaire_items}
\centering
\scriptsize
\setlength{\tabcolsep}{3pt}
\renewcommand{\arraystretch}{0.98}
\begin{tabularx}{\columnwidth}{@{}lX@{}}
\toprule
ID & Item \\
\midrule

\multicolumn{2}{@{}l}{\textit{Cognitive load}}\\
TL1 & The running task was mentally demanding. \\
TL2 & The task required considerable thought and judgment. \\
TL3 & I had to work hard to meet the task requirements. \\
TL4 & The task made me feel frustrated or irritated. \\
TL5 & Overall, the task load was high. \\
SR1 & I had to decide whether to speed up, slow down, or maintain my pace. \\
SR2 & I had to continuously monitor my exercise state. \\
SR3 & I had to repeatedly make pacing decisions. \\
SR4 & Maintaining an appropriate intensity required considerable mental effort. \\
SR5\(^{R}\) & I could focus on running rather than managing my HR or pace. \\

\midrule
\multicolumn{2}{@{}l}{\textit{Immersion}}\\
FL1 & I was able to settle naturally into my running rhythm. \\
FL2 & The running process felt continuous and smooth. \\
FL3\(^{R}\) & My running rhythm was frequently interrupted. \\
FL4 & The overall process felt easy, natural, and smooth. \\
FL5 & I felt engaged in the run. \\
EN1 & I liked this way of running. \\
EN2 & I would be willing to experience this way of running again. \\
EN3 & This approach made running more interesting. \\
EN4 & I found the running experience enjoyable. \\
EN5\(^{R}\) & I found this way of running boring. \\

\midrule
\multicolumn{2}{@{}l}{\textit{System acceptance}}\\
SA1 & I think this system is suitable for novice runners. \\
SA2 & This system could help me better regulate my running intensity. \\
SA3 & I would recommend this approach to novice runners. \\
SA4 & If available, I would use this system in my daily running. \\

\bottomrule
\end{tabularx}
\vspace{1mm}

\raggedright
\(^{R}\)Reverse-scored item.
\end{table}

\bibliographystyle{IEEEtran}
\bibliography{references}

\end{document}